%% file: camera-ready.tex
\documentclass[runningheads]{llncs}
\usepackage[T1]{fontenc}
\usepackage{url}

\usepackage{graphicx}
\usepackage{float}
\usepackage{fontspec}
\usepackage[scheme=plain]{ctex}
\usepackage{booktabs}
\usepackage{makecell}
\usepackage{multirow}
\usepackage{enumitem}
\usepackage{subcaption}
\usepackage{comment} 
\usepackage{subcaption}
\usepackage{multirow}
\usepackage{hyperref}
\graphicspath{{figures/}}
\begin{document}
\mainmatter              
\title{A Comprehensive Dataset and Benchmark for Empathetic Responses in Online Communities}
\titlerunning{Dataset and Benchmark for Empathetic Responses}  
%
\author {Shihao Qi\textsuperscript{\dag}\inst{1}, Jiayi Lyu\textsuperscript{\dag}\inst{1}, Ming Liao \textsuperscript{*}\inst{1}, Rong Xiang\textsuperscript{*}\inst{1}, Jing Li\inst{1}}
\authorrunning{Shihao Qi et al.} 

\tocauthor{Shihao Qi, Jiayi Lyu, Ming Liao, Rong Xiang, Jing Li}

\institute{The Hong Kong Polytechnic University, Hong Kong SAR, China\\
\email{24052653g@connect.polyu.hk, 23112427g@connect.polyu.hk, ming-ted.liao@polyu.edu.hk, rong-chris.xiang@polyu.edu.hk, jing-amelia.li@polyu.edu.hk}
}

\maketitle              
\pagenumbering{gobble} 

\begingroup
\renewcommand\thefootnote{}
\footnotetext{\textsuperscript{\dag}These authors contributed equally to this work.}
\footnotetext{\textsuperscript{*}Corresponding author.}
\footnotetext{\textsuperscript{1}\url{https://github.com/QI-Joe/Dataset-and-Benchmark-for-Empathetic-Responses}}
\endgroup
\begin{abstract}
While digital platforms facilitate a continuous influx of personal self-disclosure, the ephemeral nature of social media streams often precipitates a ``void of invisibility," where emotional expressions are marginalized by information density. This research addresses the challenge of autonomous empathetic comment generation—a critical component for fostering prosocial digital ecosystems. Prevailing methodologies have historically relied on sanitized, dyadic, and manually curated datasets; however, these frameworks fail to encapsulate the organic, unstructured, and multi-layered nuances of real-world social interaction. To bridge this disconnect, we introduce a high-fidelity dataset comprising approximately 140,000 posts and 850,000 empathetic responses spanning five distinct thematic domains. By benchmarking state-of-the-art open-source Large Language Models (LLMs) across diverse experimental settings, we demonstrate that current architectures encounter a significant performance ceiling when confronted with authentic human affect. Experimental results show that our dataset is more challenging to comprehend by models. For example, LLaMA3.1, with all empathetic comments, only achieved a $12.42$ average BLEU score in the dataset ``Workplace Roast Conference''. These observations emphasize the nature, causality, and complexity of our dataset. For further research, fine-tuned model weights and benchmark framework are publicly accessible on Github\textsuperscript{1}.
\keywords{Empathetic Comment Generation $\cdot$ Social Media Benchmark $\cdot$ Large Language Models}
\end{abstract}

\input{chapter/introduction}

\input{chapter/related_work}
\input{chapter/data_collection}
\input{chapter/experiments}
\input{chapter/conclusion_future_work}

\bibliographystyle{splncs04}
\bibliography{references}

\end{document}

%% file: chapter/introduction.tex
\section{Introduction}

Social platforms have become the default stage for public vulnerability, where users share their private struggles in a fundamental search for validation and support. However, the sheer density of content often turns these platforms into a ``void," where meaningful disclosures are buried by the algorithm before they can receive a response. This digital silence carries a heavy psychological toll; when users reach out and receive no feedback, the resulting sense of social exclusion can actively damage mental well-being. To break this cycle, we propose that AI must move beyond simple pattern matching toward genuine emotional reasoning. If systems can accurately interpret the nuances of human distress and generate authentic, empathetic replies, they can provide the immediate presence that human networks currently fail to deliver effectively, acting as a safety net against the adverse consequences of online neglect.

\input{tables/intro_example}

\vspace{-2em}


Current benchmarks in empathetic response generation~\cite{Bilquise2022EmotionallyIC,Lee2024ACM} largely rely on dialogues born in a vacuum. These datasets~\cite{rashkin-etal-2019-towards} are built in sterile, controlled environments where annotators follow a strict script: they are handed a prompt, told how to feel, and instructed exactly when to speak. While technically empathetic, these exchanges are stiff and predictable. They lack the raw, unpredictable energy of social media, where conversations don't follow a recipe and the emotional stakes are real. Because these models are trained on such rigid scripts, they struggle to survive in the wild, casual landscape of actual internet discourse.

To concretely illustrate these characteristic social‑media properties, we
present a real‑world example taken from the ``Douban'' platform in
Table~\ref{tab:intro_example}. 
The contrast is striking. LLMs
such as GPT‑4 respond with an empty, generic statement and offer suggestion
that carry little practical value, whereas the authentic empathetic comment
addresses the poster’s distress with direct, heartfelt comfort. This genuine
expression of empathy, in turn, elicits an appreciative reply from the poster,
signalling that emotional resonance has occurred. We therefore arrive at the
following observation: \textit{Most empathetic comments in social media can
induce resonances when people share their feelings.} In precise terms, we
define an empathetic comment as one that prompts the original poster to reply
and further disclose their emotional state. To empirically verify this observation against real-world conversational noise, we conduct a blind discriminative study in Section~\ref{sec:data_analysis}. Cross-evaluations via multiple LLM-as-Judges confirm that replied comments score significantly higher in true empathy than non-replied ones, proving their high signal-to-noise ratio.

In this work, we move empathy research out of the laboratory and into the unpredictable environment of social media. We introduce a massive benchmark comprising approximately $140{,}000$ posts and $850{,}000$ empathetic comments across five distinct social communities. By shifting from scripted dialogues to raw, organic interactions, we provide a more rigorous testing ground for the next generation of affective AI. Our primary contributions are:

$\bullet$ We release the first large-scale dataset of 140,000 posts and 850,000 comments, replacing staged dialogues with the natural, casual, and multi-faceted interaction of social communities.

$\bullet$ We perform an extensive experimental analysis of leading large
language models on this benchmark, highlighting their capabilities
and limitations, and we delineate concrete directions for advancing
empathetic response generation.

%% file: tables/intro_example.tex
\begin{table}[!ht]\small        
    \centering
    \renewcommand{\arraystretch}{1.5}
    \begin{tabular}{ll}
    \hline
        \rule{0pt}{70pt}
        \textbf{Source Message:}&
        \footnotesize
\makecell[l]{
        Newbie bank teller here, wanting to cry every day.\\
        Only now do I realize the job itself isn't the\\
        hard part. Every day the boss breathes down our\\
        necks over KPIs and "reflections," barking at us:\\
        "What the hell do we pay you for?" I feel like a\\
        glorified, failing salesman. I don't even dare\\
        drink water to avoid bathroom breaks; zero lunch\\
        hours, just inhaling food at my desk. Can't leave\\
        until the boss clears us. I dream of spreadsheets.\\
        Slaving away, yet treated like a slacker. Thinking\\
        of it makes me tear up. Dunno how long I can last.
}
        \\
        \hline
        \rule{0pt}{61pt}
        \textbf{Comment Message:}&
        \footnotesize
        \makecell[l]{
        Big hugs. Hang in there, we’ve all been there. I\\
        interned at a bank and the pressure was insane.\\
        Honestly, your boss knows you're a rookie—they\\
        don't expect you to be a master yet. They started\\
        as newbies once too. Half the time the yelling is\\
        tough love to make you grow; the other half, they're\\
        taking their own crappy moods out on you. It’s\\
        a subconscious hazing ritual. Just absorb what\\
        you can, eat well, get some sleep. You've got this!
        }
        \\
        \hline
        \rule{0pt}{7pt}
        \textbf{Reply from the poster:}&
        \footnotesize
        \makecell[l]{
        Yeah, thanks so much! Put things into perspective. 
        }
        \\
        \hline
        \rule{0pt}{40pt}
        \textbf{Comment from GPT-4:}&
        \footnotesize
        \makecell[l]{
        It sounds like you are experiencing significant\\
        workplace stress and frustration. I recommend\\
        proactively seeking support, setting clear boundaries\\
        with management, and finding positive outlets for\\
        your emotions. Ultimately, prioritize your personal\\
        well-being over the job. Wishing you the best of luck!
        }
        \\
        \hline
    \end{tabular}
    \caption{A real-life example from ``Douban''.}
    \label{tab:intro_example}
\end{table}

%% file: chapter/related_work.tex
\section{Related Work}

\subsection{Empathy Generation}

Recent advancements in natural language processing increasingly focus on modeling empathy within conversational agents. Early efforts primarily approached empathy as an affective alignment process. For instance, Shen et al.\cite{shen-etal-2021-constructing-emotional} conceptualized empathetic dialogue as a bidirectional interaction, proposing a dual-generative framework guided by an emotional consensus vector and leveraging pseudo-empathy samples to overcome paired data limitations. Parallel research explored empathy detection in high-stakes domains like psychological counseling. Pérez-Rosas et al.\cite{perez-rosas-etal-2017-understanding} developed a robust classifier to predict counselor empathy, demonstrating that linguistic markers, acoustic signals, and interaction dynamics strongly indicate empathetic engagement.

Building upon these foundational tasks, subsequent studies introduced sophisticated training paradigms to improve generalization. Hosseini and Caragea~\cite{hosseini-caragea-2021-distilling-knowledge} employed multi-task learning and knowledge distillation to integrate sentiment and emotion directly into empathy classification. Furthermore, they introduced the fine-grained TwittEmp dataset and explored unsupervised domain adaptation to bridge distribution shifts across diverse domains.

Despite these methodological strides, the conceptualization of empathy in computational linguistics remains limited. As highlighted by Lahnala et al.~\cite{lahnala-etal-2022-critical}, prevailing literature disproportionately emphasizes affective coherence and surface-level emotion detection. By neglecting cognitive empathy, the capacity to deeply understand rather than merely mirror a user's state, current approaches face a significant bottleneck. This critical gap motivates the need for frameworks that transition from emotional mimicry toward genuine cognitive modeling.

\subsection{Socially-Aligned LLMs}


The rapid proliferation of large language models has prompted extensive investigation into their socio-technical implications. Foundational surveys~\cite{DBLP:journals/corr/abs-2102-02503,DBLP:journals/corr/abs-2108-07258} establish that while these models exhibit unprecedented capabilities across diverse modalities, they simultaneously introduce critical vulnerabilities regarding human value alignment, social inequity, and disinformation. Empirical evaluations further delineate these risks. For instance, Lin et al.~\cite{lin-etal-2022-truthfulqa} demonstrated that scaling up model parameters paradoxically increases the generation of falsehoods by amplifying training data biases. Similarly, Gehman et al.~\cite{gehman-etal-2020-realtoxicityprompts} utilized a large-scale prompt dataset to reveal that uncurated pretraining corpora are the root cause of persistent toxic degradation, while Venkit et al.~\cite{venkit-etal-2022-study} exposed deep-seated implicit biases, noting that pre-trained representations systematically assign negative sentiment to contexts involving people with disabilities.

To mitigate these systemic flaws, recent research has shifted toward sophisticated intervention strategies. One prominent direction involves structural debiasing, where reinforcement learning frameworks are deployed to neutralize political and demographic biases in generated text~\cite{DBLP:journals/corr/abs-2104-14795}. Reinforcement learning is essential for structural debiasing because it uses human feedback to automatically penalize harmful text generation \cite{ouyang2022training}. This continuous scoring method actively pushes the model's underlying representations away from toxic outputs while maintaining safe, natural conversations \cite{zou2024representation}. However, this system remains highly vulnerable to reward hacking \cite{gao2023scaling} and still struggles to resolve complex, multi-faceted social biases \cite{casper2023open}.

These limitations reveal a conceptual flaw: current alignment paradigms are strictly defensive. Merely teaching models what to avoid fails to equip them to genuinely understand human distress. Consequently, the field must transition from suppressing negative outputs toward proactive emotional alignment. While Zhou et al.~\cite{zhou-etal-2023-facilitating} utilized mixture-of-experts reinforcement learning to tailor support, architectural upgrades alone remain insufficient. The ultimate goal is aligning the model's latent behaviors with authentic human emotions, ensuring agents can process and validate real-world psychological distress. This necessary shift from structural safety to emotional authenticity directly motivates our proposed benchmark.

%% file: chapter/data_collection.tex
\section{Data Collection and Analysis}

According to previous research, empathy data is difficult to recognize~\cite{empathy_data} because no obvious traits indicate whether a piece of text is empathetic. Prior efforts~\cite{rashkin-etal-2019-towards} relied heavily on crowd-workers to script one-on-one dialogues, which is time-consuming, expensive, and different from the real-life social media format. To bridge this gap, we shift from subjective labeling to a functional metric. We observe that \textit{\textbf{most empathetic comments in social media can induce resonances when people share their feelings.}} When a user post a personal experience(positive or negative), responses that successfully draw the original poster back usually are empathetic. Based on this, we build up our empathy dataset on social media. Specifically, we first introduce the collection process in section~\ref{sec:data_collection} and then conduct data analysis in section~\ref{sec:data_analysis}.

\subsection{Data Collection}\label{sec:data_collection}

``豆瓣''~(i.e., Douban) is one of the largest discussion platforms in China, where many people post their feelings or experiences regarding certain topics. We first collected data before April 17, 2024, from the following discussion groups where users tend to seek support or interactions: ``职场体验讨论小组''~(\textit{Workplace Experience Discussion Group}, WEDG), ``职场吐槽大会''~(\textit{Workplace Roast Conference}, WRC), ``人间情侣观察''~(\textit{Observation of Human Couples}, OHC), ``人生问题研究社''~(\textit{Life Problem Research Society}, LPRS), and ``上班这件事''~(\textit{The Matter of Going to Work}, MGW). After the raw data was collected, pre-processing was conducted by: (1) removing posts containing keywords like ``delete''.
(2) discarding short, repetitive entries (posts under nine words; comments under five words) to eliminate low-content noise like ``thanks''. 
(3) excluding posts without replies, as they offer no evidence of empathetic exchange. 
In total, $143,704$ posts with corresponding comments and replies were collected. Comments were divided into ``empathetic'' and ``non-empathetic'' based on the ``engaging factor'' whether posters reply to the comments. Overall statistics and details of each category are shown in Table~\ref{sta_info} and Table~\ref{sta_len}.

\input{tables/sta_info}

\subsection{Data Analysis}\label{sec:data_analysis}

According to Table~\ref{sta_info}, empathetic comments are significantly fewer than non-empathetic ones, approximately only one-third of the non-empathetic comments. Table~\ref{sta_len} illustrates that empathetic comments generally exhibit greater length than non-empathetic ones. We argue this phenomenon may be because empathetic comments are usually more detailed and patient.
\input{tables/sta_len}

\begin{figure}[htbp]
    \centering
    \begin{subfigure}[b]{0.48\linewidth}
        \centering
        \includegraphics[width=\linewidth]{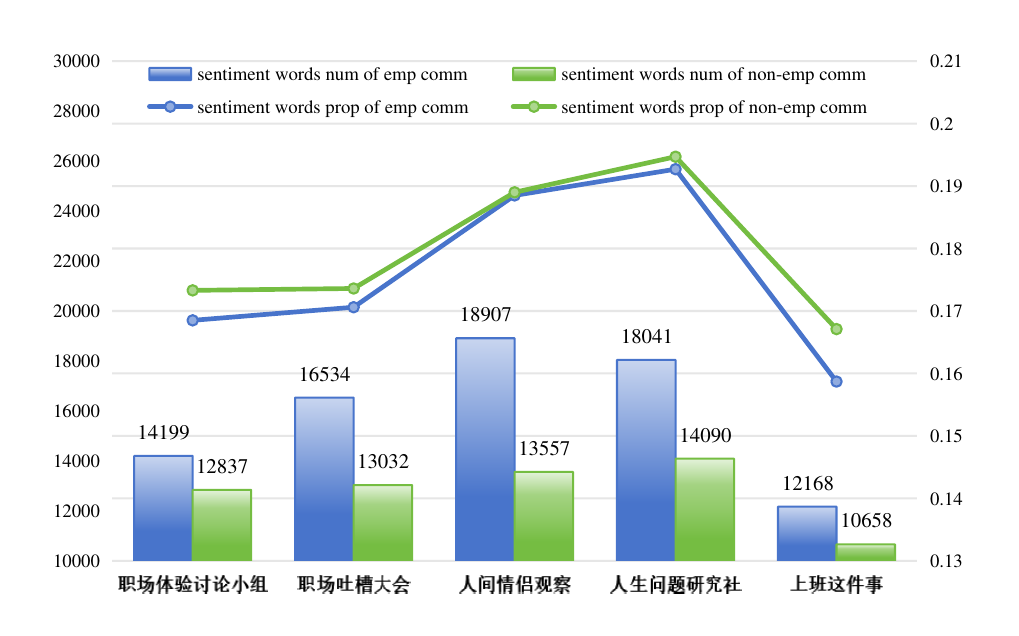}
        \caption{Sentiment words proportions.}
        \label{semword}
    \end{subfigure}
    \hfill 
    \begin{subfigure}[b]{0.48\linewidth}
        \centering
        \includegraphics[width=\linewidth]{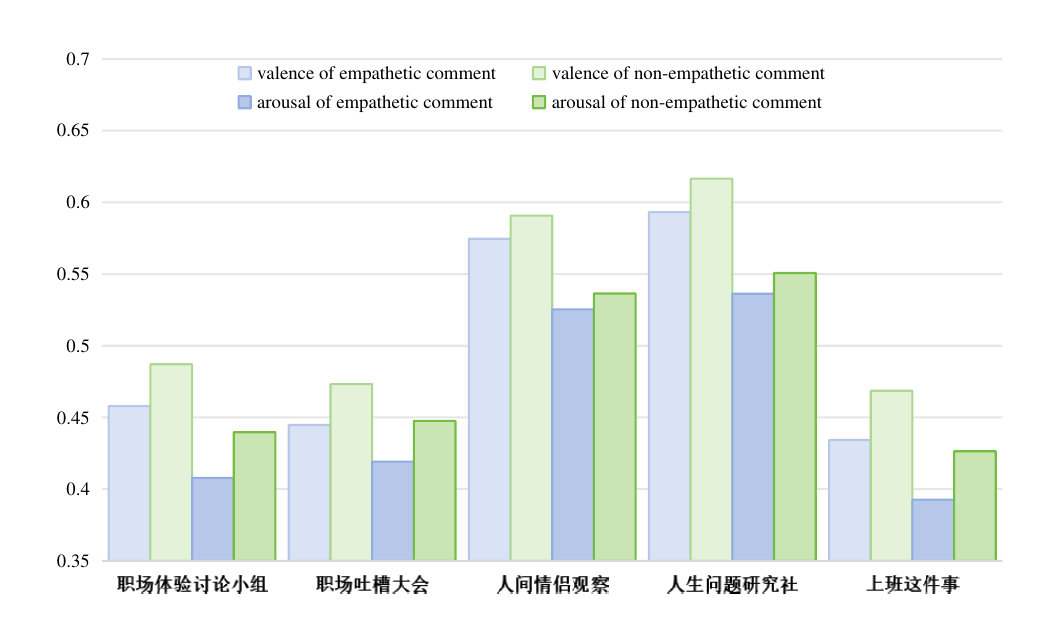}
        \caption{Valence and arousal analysis.}
        \label{valaro}
    \end{subfigure}
    
    \caption{Analysis of sentiment and emotional dimensions in empathetic vs. non-empathetic comments. Dataset from left to right are WEDG, WRC, OHC, LPRS, and MGW for 2 plots.}
    \label{fig:combined_analysis}
\end{figure}

To further investigate the attributes and differences of empathetic and non-empathetic comments, we randomly sampled $3,000$ empathetic and $3,000$ non-empathetic comments from each group, respectively. Based on the Chinese Sentiment Dictionary HOWNET~\cite{hownet}, we calculated the proportions of positive and negative sentiment words in the comments, as depicted in Figure~\ref{semword}. Although both types of comment have relatively similar proportions of sentiment words, empathetic comments have a much higher number of sentiment words, indicating that empathy is usually expressed through emotions.

\begin{table}[b]\small\centering
\resizebox{\linewidth}{!}{%
\begin{tabular}{ll ccccc}
\hline
\textbf{Dataset} & \textbf{Metric} & \textbf{\makecell{职场体验讨论小组 \\ (WEDG)}} & \textbf{\makecell{职场吐槽大会 \\ (WRC)}} & \textbf{\makecell{人间情侣观察 \\ (OHC)}} & \textbf{\makecell{人生问题研究社 \\ (LPRS)}} & \textbf{\makecell{上班这件事 \\ (MGW)}} \\
\hline
\multirow{4}{*}{\textbf{Replied}} 
 & Empathy   & 3.09 & 3.20 & 3.47 & 2.97 & 3.03 \\
 & Relevance & 3.33 & 3.33 & 3.71 & 3.20 & 3.24 \\
 & Fluency   & 4.00 & 3.97 & 3.93 & 3.88 & 3.92 \\
 & Overall   & 3.37 & 3.41 & 3.70 & 3.22 & 3.28 \\
\hline
\multirow{4}{*}{\textbf{Non-replied}} 
 & Empathy   & 2.20 & 2.27 & 2.65 & 2.15 & 2.12 \\
 & Relevance & 2.86 & 2.84 & 3.25 & 2.79 & 2.86 \\
 & Fluency   & 3.59 & 3.67 & 3.82 & 3.52 & 3.60 \\
 & Overall   & 2.70 & 2.77 & 3.14 & 2.64 & 2.68 \\
\hline
\end{tabular}%
}
\caption{Empirical validation of the metrics across five discussion groups.} 
\label{tab:proxy_validation}
\end{table}



We use the Chinese EmoBank~\cite{chineseemobank,chineseemobank2} to measure comment valence (positivity) and arousal (intensity). As Figure~\ref{fig:combined_analysis} shows, non-empathetic responses are often superficial, relying on sentiment without depth. Conversely, empathetic comments prioritize practical support over simple emotional reactions. This pragmatic approach provides the substantive engagement users actually seek, serving as the primary goal for our LLM generation.

Further analysis of Figure~\ref{semword} and Figure~\ref{valaro} confirms that non-empathetic comments tend to feature more emotional words and stronger emotions. Conversely, empathetic comments, while more verbose, predominantly maintain a neutral tone. As exemplified in Table~\ref{tab:intro_example}, non-empathetic comments often provide superficial responses that merely echo sentiments without substantive meaning. In contrast, empathetic comments typically transcend emotional reactions to offer practical suggestions, crucial for posters seeking meaningful engagement.

To validate our engagement metrics, Table~\ref{tab:proxy_validation} contrasts replied versus non-replied comments. Specifically, we randomly sampled $100$ replied and $100$ non-replied comments per dataset and evaluated them across four dimensions using an LLM-as-a-Judge paradigm. To ensure robustness, ChatGLM5.2~\cite{glm5} and Qwen3.7-Max~\cite{qwen3} were employed as evaluators, with their aggregated average serving as the final score for each dimension. The substantial score gap confirms that poster re-engagement reliably filters genuine empathy from conversational noise. The evaluation covers four fundamental dimensions: \textbf{Empathy} gauges authentic emotional resonance and appropriate sentiment; \textbf{Relevance} tracks alignment with the original post's specific context; \textbf{Fluency} evaluates linguistic naturalness and readability; and \textbf{Overall} assesses emergent conversational utility, measuring the holistic capacity to act as an effective digital safety net. Each dimension was rated on a five-point scale, and we report the averaged results to verify the validity of our metric.

As reported in Table~\ref{tab:proxy_validation}, replied comments consistently outperform the non-replied cohort across all five thematic domains, exhibiting a marked surge in both Empathy and Overall conversational pull. This pronounced scoring gap empirically confirms that poster re-engagement acts as an effective denoising filter, proving that our data collection captures genuine affective resonance rather than random conversational banter. 

%% file: tables/sta_info.tex
\begin{table}[htbp]\small\centering
    \centering
    \scalebox{0.75}{
    \begin{tabular} {lccccc}
    \toprule
    \textbf{Group Name} & \textbf{\# Post} & \textbf{\# Comment} & \textbf{\makecell[l]{\# Empathetic\\ Comment}} & \textbf{\makecell[l]{\# Non-Empathetic \\Comment}} & \textbf{\# Word} \\
    \midrule
    \textbf{职场体验讨论小组 (WEDG)} & $8,506$ & $177,397$ & $46,055\ \ (25.96\%)$ & $131,342\ (74.04\%)$ & $89,461$ \\
    \textbf{职场吐槽大会(WRC)} & $21,524$ & $545,627$ & $124,504\ (22.82\%)$ & $421,123\ (77.18\%)$ & $156,205$ \\ 
    \textbf{人间情侣观察(OHC)} & $39,093$ & $998,098$ & $230,578\ (23.10\%)$ & $767,520\ (76.90\%)$ & $183,623$ \\ 
    \textbf{人生问题研究社(LPRS)} & $36,951$ & $807,779$ & $205,085\ (25.39\%)$ & $602,694\ (74.61\%)$ & $200,810$ \\
    \textbf{上班这件事(MGW)} & $37,630$ & $1,042,932$ & $250,000\ (23.98\%)$ & $792,732\ (76.02\%)$ & $236,661$\\
    \bottomrule
    \end{tabular}
    }
    \caption{The number of posts, comments, empathetic comments, non-empathetic comments, and replies from the posters for each group.}
    \label{sta_info}
\end{table}

%% file: tables/sta_len.tex
\begin{table}[htbp]\small\centering
    \centering
    \scalebox{0.8}{
    \begin{tabular} {lccccc}
    \toprule
    \textbf{Group Name}&  \textbf{\makecell[l]{Post \\Len.}} & \textbf{\makecell[l]{Comment \\Len.}} & \textbf{\makecell[l]{Empathetic \\Comment Len.}} & \textbf{\makecell[l]{Non-Empathetic\\ Comment Len.}} & \textbf{\makecell[l]{Reply from \\Poster Len.}} \\
    \midrule
    \textbf{职场体验讨论小组(WEDG)} & $287.17$ & $38.65$ & $46.80$ & $36.03$ & $28.83$ \\
    \textbf{职场吐槽大会(WRC)}
    & $300.81$ & $41.32$ & $50.82$ & $38.81$ & $32.48$ \\ 
    \textbf{人间情侣观察(OHC)}
    & $300.14$ & $40.37$ & $53.34$ & $36.83$ & $31.19$ \\ 
    \textbf{人生问题研究社(LPRS)}
    & $247.68$ & $40.13$ & $47.32$ & $37.33$ & $29.09$ \\
    \textbf{上班这件事(MGW)}
    & $238.81$ & $34.93$ & $40.35$ & $33.17$ & $27.28$\\
    \toprule
    \end{tabular}
    }
    \caption{The average length of the posts, comments, empathetic comments, non-empathetic comments, and replies from the posters for each group.}
    \label{sta_len}
\end{table}

%% file: chapter/experiments.tex
\section{Experiments}

There are two sections in this chapter. We first introduce experimental setup in section~\ref{sec:experimental_setup}, which includes the models and the settings we used, detailed model hype parameters, evaluation metrics, etc. We then present the experimental results and analysis in section~\ref{sec:experimental_result_and_analysis}. This section consists of the performances of LLMs under different settings and human evaluation results.

\subsection{Experimental Setup}\label{sec:experimental_setup}

\subsubsection{Models}\label{ssec:experimental_setup:models}

We evaluate our benchmark using three representative open-source LLMs: \underline{ChatGLM3}\footnote{\url{https://github.com/THUDM/ChatGLM3/tree/main}}, a 6B-parameter bilingual model designed for Chinese and English contexts~\cite{glm2024chatglm,du2022glm}, \underline{LLaMA2}\footnote{\url{https://github.com/meta-llama/llama}}, Meta’s 7B-parameter pre-trained model~\cite{Touvron2023Llama2O}, and \underline{LLaMA3.1}\footnote{\url{https://github.com/meta-llama/llama-models}}, Meta's advanced 8B-parameter foundational model~\cite{llama3}. To investigate how varying levels of supervision influence emotional resonance, we test these models under three experimental settings: (1) \underline{\textit{w/o tuning}} serves as a zero-shot baseline to gauge the models' native empathetic capabilities; (2) \underline{\textit{w/ full cmnts}} involves fine-tuning the models on the complete set of empathetic responses associated with each post; and (3) \underline{\textit{w/ one rand cmnt}} adopts a more constrained approach, where a single, randomly sampled empathetic comment per post is used for training. This comparison allows us to determine whether a "more-is-better" data strategy actually translates to higher quality social interaction.
\subsubsection{Workflow}\label{ssec:experimental_setup:flow}

We present our end-to-end experimental workflow, with an architectural overview illustrated in Figure~\ref{fig:flowchart}. First, we fine-tune the candidate LLM on the curated paired corpus $(P_i, C_i)$ to generate empathetic responses, directly minimizing the conditional autoregressive negative log-likelihood. This supervision drives the model to align its latent representations with authentic human affective patterns. Next, we evaluate performance on a held-out validation set at each training epoch, retaining the checkpoint parameters $\theta^{*}$ that yield the lowest validation loss. Finally, during test-time inference, given only an unseen post $P_i$, the model generates $\hat{C_i}$, which we benchmark against the ground-truth $C_i$ across BLEU and related lexical metrics.

\input{figures/flowchart}
\subsubsection{Implementation Details}\label{ssec:experimental_setup:implementation_details}

We implemented these three models with Pytorch. We employed LoRA~\cite{hu2022lora} for fine-tuning. For both posts and comments, we set the maximum length to 256. Training, validation, and testing sets were split according to the ratio of $7:1.5:1.5$. For \underline{ChatGLM3}~\cite{liu2022p}, we set the batch size to $4$, lora\_rank to $8$, lora\_alpha to $32$, lora\_dropout to $0.1$ and learning rate to $0.00005$. For \underline{LLaMA2} and \underline{LLaMA3.1}, we set the batch size to $4$, lora\_rank to $8$, lora\_alpha to $32$, lora\_dropout to $0.05$ and learning rate to $0.0001$.   

\subsubsection{Evaluation Metrics}\label{ssec:experimental_setup:evaluation_metrics}
\textbf{Automatic Evaluation.}
\textbf{Automatic Evaluation.}
We adopted several automatic evaluation metrics to measure LLM performance. First, we employed Perplexity~\cite{ppl} and BLEU~\cite{bleu} to measure similarity against ground-truth comments. We then adopted Rouge-1 (R-1), Rouge-2 (R-2), and Rouge-L (R-L)~\cite{rouge} to evaluate n-gram coverage. We also utilized Distinct-1 (D-1) and Distinct-2 (D-2)~\cite{distinct} to measure generation diversity. Meanwhile, emotion classification accuracy (E-Acc) was computed by feeding both generated outputs and references into a fine-tuned RoBERTa model~\cite{borisov2026multilingual} predicting 11 emotion categories. Lastly, the semantic metric BERTScore F1 (B-F1) is calculated using XLM-RoBERTa-large~\cite{XMT-Roberta}.

\textbf{Human Evaluation.} To determine whether the generated responses successfully bridge the gap between machine output and human-like discourse~\cite{fu-etal-2023-e,Li2020KnowledgeBF}, we conducted a manual study on two representative subsets: ``\textit{Workplace Experience Discussion Group}'' and ``\textit{Life Problem Research Society}''. Two independent annotators were tasked with scoring the model outputs across the same four fundamental dimensions mentioned in Section~\ref{sec:data_analysis}.

\subsection{Experimental Result and Analysis}\label{sec:experimental_result_and_analysis}

This section presents the settings on five dataset in subsection~\ref{ssec:autEomatic_evaluation_results}. We then discuss human evaluation results on two datasets. At last, we demonstrate the case study of two examples and analyze the shortcomings among ChatGLM3, LLaMA2, and LLaMA3.1 on empathetic comment generation.

\input{tables/main-result}

\subsubsection{Automatic Evaluation Results}\label{ssec:autEomatic_evaluation_results}

Table~\ref{tab:results} summarizes the automatic evaluation results of ChatGLM3, LLaMA2, and LLaMA3.1 across all five datasets under our three experimental configurations. A holistic comparison of these multi-dimensional metrics yields the following primary takeaways:

\begin{enumerate}

\item \textbf{ChatGLM3, LLaMA2, and LLaMA3.1 struggle to produce human-like empathetic comments.} Performance across BLEU and ROUGE benchmarks is average, suggesting the models are merely mimicking surface patterns. Moreover, low D-1 and D-2 scores highlight a lack of diversity in their responses. These findings suggest that capturing the spontaneous, creative nature of human empathy remains a major hurdle for current models.

\item \textbf{Fine-tuning can significantly improve the performances of LLMs.} Performance comparisons without fine-tuning and fine-tuning with one random or all the empathetic comments show fine-tuning can significantly improve the models' performances under all the evaluation metrics.

\item \textbf{LLaMA3.1 exhibits superior adaptation to social discourse.} Across all settings and groups, LLaMA3.1 consistently outperforms ChatGLM3 and LLaMA2. On an architectural level, LLaMA3.1 utilizes Grouped-Query Attention (GQA) and a vastly scaled model capacity, allowing it to process long, complex emotional contexts with much higher efficiency and accuracy. Meanwhile, ChatGLM3 performs better than LLaMA2 because it is natively optimized for conversational dialogue flow, whereas LLaMA2 struggles to adapt to the informal, reactive style of social media commentary.

\item \textbf{The settings of one random comment and all empathetic comments show similar performance.} Performance comparisons between the fine-tuning settings using all empathetic comments (\textit{w/ full cmnts}) versus a single randomly selected comment (\textit{w/ one rand cmnt}) demonstrate that scaling data volume within a multi-comment-to-single-post learning paradigm does not yield distinct performance improvements. This can be attributed to divergent emotional respond and highly varied expressive methods across multiple comments for the same post. This stylistic variance confuse the model during training, driving it to prefer a conservative and generic response style to avoid error. This observation indicates that the \textbf{LLMs cannot learn the features of the empathetic comments with fine-tuning only}. Consequently, this optimization bottleneck explains why the highly constrained \textit{w/ one rand cmnt} setting frequently matches or even outperforms the full data paradigm. 

\end{enumerate}
\vspace{-2em}
\input{tables/human_eva}

\subsubsection{Human Evaluation Results}\label{ssec:human_evaluation_results}

Table~\ref{tab:humam_eva} demonstrates the human evaluations of ChatGLM3, LLaMA2 and LLaMA3.1. The following findings are observed:

\begin{enumerate}

\item \textbf{LLMs perform best at Relevance while worst at Fluency.} LLMs perform best at relevance and worst at fluency, demonstrating that they are better at language comprehension and worse at language generation. This gap suggests that topical comprehension is much easier for LLMs than stylistic generation. The moderate Empathy scores show that LLMs cannot understand implicit emotions well, indicating the difficulty of empathy generation.

\item \textbf{LLaMA3.1 demonstrates a consistent lead over ChatGLM3 and LLaMA2.} LLaMA3.1 demonstrates a clear advantage in both fluency and emotional alignment, offering natural and practical suggestions that closely mirror the authentic, real-life human response. ChatGLM3 also displays acceptable context comprehension but generates a significantly more rigid, instructional response, while LLaMA2 exhibits severe fluency degradation and fractured syntax. This performance hierarchy, where LLaMA3.1 consistently leads followed by ChatGLM3 and LLaMA2, directly echoes our automation evaluation findings in subsection ~\ref{ssec:autEomatic_evaluation_results}. However, the gap is much smaller in Empathy and Relevance, showing that LLaMA2 can still understand the semantics and express appropriate emotions.
\end{enumerate}

To round off this subsection, a methodological boundary must be clarified regarding our quantitative tables. Although Table~\ref{tab:proxy_validation} and Table~\ref{tab:humam_eva} share the identical four-dimensional rubric, they serve entirely distinct diagnostic functions: Table~\ref{tab:proxy_validation} evaluates the \textbf{inherent quality of our ground-truth dataset} via an LLM-as-a-Judge, whereas Table~\ref{tab:humam_eva} assesses the \textbf{generation quality of LLM replies} via human annotators. Consequently, these two evaluations target fundamentally different diagnostic objects, acting as complementary pillars of our benchmark rather than direct comparators.  

\vspace{-1em}
\subsubsection{Case Study}\label{ssec:case_study}
\input{tables/case}
Table~\ref{tab:case_study:subtable1} shows acceptable fluency but poor relevance and incorrect empathy. Specifically, LLMs fail to understand the post, especially the term ``efficiency''. Therefore, they miss that the poster is complaining about time wasted due to colleagues' harsh attitudes. Although LLMs recognize the annoyance, semantic misunderstandings restrict their empathy to a superficial level.

Table~\ref{tab:case_study:subtable2} demonstrates a scenario where LLMs successfully comprehend the underlying context of the post. LLaMA3.1 exhibits superior fluency and appropriate empathy by offering natural, practical suggestions, whereas ChatGLM3 shows moderate empathy and LLaMA2 suffers from severe fluency degradation. This aligns with our human evaluation findings in subsection~\ref{ssec:human_evaluation_results}, where LLaMA3.1 consistently outperforms the other two models. However, the remaining emotional gap across architectures indicates that supervised fine-tuning remains insufficient for LLMs to fully generate high-fidelity human empathy.

%% file: figures/flowchart.tex
\begin{figure}[t]
    \centering
    \includegraphics[width=0.9\linewidth]{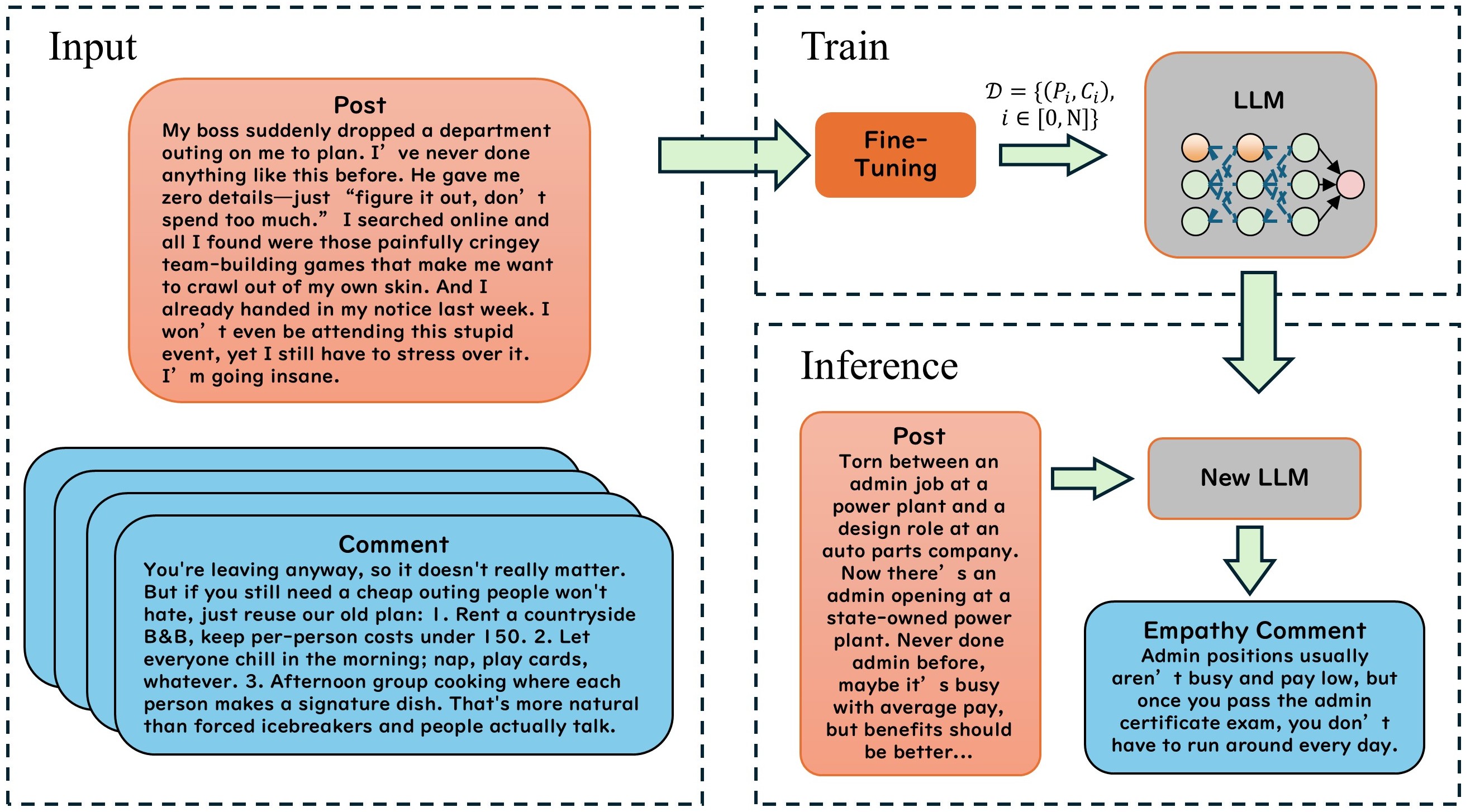}
    \caption{The workflow of the experiments.}
    \label{fig:flowchart}
\end{figure}

%% file: tables/main-result.tex
\begin{table}[htbp]
    \centering
    \resizebox{\textwidth}{!}{%
    \begin{tabular}{lll cccccccccc}
        \toprule
        \textbf{Dataset} & \textbf{Model} & \textbf{Setting} & \textbf{PPL} & \textbf{B1} & \textbf{B2} & \textbf{R1} & \textbf{R2} & \textbf{RL} & \textbf{D1} & \textbf{D2} & \textbf{E-Acc} & \textbf{B-F1} \\
        \midrule

        \multirow{9}{*}{\makecell[l]{上班这件事 \\ (MGW)}} 
            & \multirow{3}{*}{LLaMA3.1-8B} 
                & w/o tuning           & 112.7518 & 13.00 & 2.08 & 0.1209 & 0.0076 & 0.0937 & 0.35 & 8.44 & 68.25 & 86.21 \\
            &                           & one random comment   & 35.6051 & 10.34 & 3.75 & 0.1218 & 0.0117 & 0.1059 & 0.49 & 9.80 & 67.28 & 86.68 \\
            &                           & full comment         & 32.8914 & 13.76 & 2.78 & 0.1377 & 0.0125 & 0.1070 & 0.31 & 7.40 & 66.56 & 86.99 \\
            \cline{3-13} 
            & \multirow{3}{*}{LLaMA2-7B} 
                & w/o tuning           & 70.3360 & 11.66 & 1.21 & 0.1080 & 0.0057 & 0.0893 & 1.84 & 12.44 & 61.57 & 75.56 \\
            &                           & one random comment   & 24.5488 & 11.27 & 2.29 & 0.1118 & 0.0111 & 0.0895 & 1.21 & 12.52 & 67.40 & 73.50 \\
            &                           & full comment         & 35.0602 & 11.35 & 2.24 & 0.1090 & 0.0105 & 0.0880 & 0.52 & 7.45 & 67.33 & 68.10 \\
            \cline{3-13}
            & \multirow{3}{*}{ChatGLM3-6B} 
                & w/o tuning           & 91.5439 & 12.33 & 1.64 & 0.1144 & 0.0066 & 0.0915 & 1.09 & 10.44 & 63.11 & 84.88 \\
            &                           & one random comment   & 40.0770 & 10.81 & 3.02 & 0.0640 & 0.0103 & 0.0527 & 0.85 & 11.16 & 68.19 & 85.86 \\
            &                           & full comment         & 38.9758 & 12.55 & 2.51 & 0.1233 & 0.0115 & 0.0975 & 0.42 & 7.42 & 67.39 & 85.77 \\
        \midrule

        \multirow{9}{*}{\makecell[l]{人生问题研究社 \\ (LPRS)}} 
            & \multirow{3}{*}{LLaMA3.1-8B} 
                & w/o tuning           & 97.1425 & 14.69 & 1.92 & 0.1252 & 0.0073 & 0.0996 & 0.69 & 10.84 & 75.81 & 86.22 \\
            &                           & one random comment   & 36.1922 & 8.90 & 2.64 & 0.1367 & 0.0132 & 0.0116 & 1.11 & 15.04 & 71.92 & 86.99 \\
            &                           & full comment         & 32.8914 & 13.76 & 2.78 & 0.1377 & 0.0125 & 0.1070 & 0.31 & 7.40 & 72.08 & 86.68 \\
            \cline{3-13}
            & \multirow{3}{*}{LLaMA2-7B} 
                & w/o tuning           & 67.7074 & 10.40 & 1.19 & 0.1147 & 0.0066 & 0.0945 & 1.68 & 12.69 & 68.23 & 76.56 \\
            &                           & one random comment   & 40.7592 & 9.05 & 1.51 & 0.1089 & 0.0088 & 0.0872 & 0.56 & 7.90 & 71.49 & 73.50 \\
            &                           & full comment         & 38.0545 & 8.38 & 1.34 & 0.1021 & 0.0079 & 0.0818 & 1.75 & 12.80 & 71.71 & 68.10 \\
            \cline{3-13}
            & \multirow{3}{*}{ChatGLM3-6B} 
                & w/o tuning           & 71.8202 & 10.86 & 1.17 & 0.1201 & 0.0060 & 0.0854 & 1.70 & 14.11 & 66.64 & 84.42 \\
            &                           & one random comment   & 59.3333 & 12.39 & 2.15 & 0.1294 & 0.0112 & 0.0908 & 0.90 & 12.33 & 72.39 & 85.41 \\
            &                           & full comment         & 62.1450 & 12.77 & 2.27 & 0.1333 & 0.0120 & 0.0934 & 0.59 & 9.98 & 71.89 & 85.54 \\
        \midrule

        \multirow{9}{*}{\makecell[l]{人间情侣观察 \\ (OHC)}} 
            & \multirow{3}{*}{LLaMA3.1-8B} 
                & w/o tuning           & 97.8596 & 15.83 & 2.14 & 0.1283 & 0.0081 & 0.0993 & 0.82 & 11.40 & 60.07 & 85.99 \\
            &                           & one random comment   & 35.1586 & 9.97 & 3.13 & 0.1542 & 0.0135 & 0.0133 & 1.06 & 12.96 & 68.37 & 86.55 \\
            &                           & full comment         & 34.7829 & 13.42 & 2.35 & 0.1432 & 0.0113 & 0.1069 & 0.83 & 10.57 & 69.04 & 86.49 \\
            \cline{3-13}
            & \multirow{3}{*}{LLaMA2-7B} 
                & w/o tuning           & 68.5075 & 10.28 & 1.12 & 0.1137 & 0.0060 & 0.0917 & 1.17 & 10.19 & 59.61 & 76.21 \\
            &                           & one random comment   & 48.5856 & 8.94 & 1.61 & 0.1063 & 0.0098 & 0.0826 & 1.68 & 12.16 & 64.19 & 69.11 \\
            &                           & full comment         & 45.3789 & 8.28 & 1.43 & 0.0997 & 0.0088 & 0.0775 & 5.25 & 19.70 & 64.25 & 68.21 \\
            \cline{3-13}
            & \multirow{3}{*}{ChatGLM3-6B} 
                & w/o tuning           & 75.4760 & 11.91 & 1.30 & 0.1241 & 0.0062 & 0.0912 & 5.30 & 27.66 & 60.31 & 81.97 \\
            &                           & one random comment   & 63.4368 & 15.38 & 2.77 & 0.1444 & 0.0149 & 0.1016 & 1.20 & 13.64 & 66.90 & 85.83 \\
            &                           & full comment         & 62.4935 & 15.28 & 2.80 & 0.1476 & 0.0145 & 0.1022 & 0.77 & 10.72 & 69.57 & 85.63 \\
        \midrule

        \multirow{9}{*}{\makecell[l]{职场吐槽大会 \\ (WRC)}} 
            & \multirow{3}{*}{LLaMA3.1-8B} 
                & w/o tuning           & 99.7133 & 15.13 & 2.22 & 0.1253 & 0.0074 & 0.0999 & 0.91 & 13.07 & 63.05 & 86.17 \\
            &                           & one random comment   & 39.6879 & 10.10 & 3.28 & 0.0119 & 0.0066 & 0.0115 & 1.43 & 17.72 & 66.86 & 86.61 \\
            &                           & full comment         & 38.2849 & 12.42 & 2.24 & 0.1399 & 0.0105 & 0.1071 & 0.94 & 13.29 & 67.85 & 86.62 \\
            \cline{3-13}
            & \multirow{3}{*}{LLaMA2-7B} 
                & w/o tuning           & 87.3793 & 9.47 & 1.05 & 0.1116 & 0.0052 & 0.0931 & 1.38 & 12.18 & 57.37 & 76.32 \\
            &                           & one random comment   & 76.5846 & 11.42 & 2.11 & 0.1262 & 0.0107 & 0.1037 & 0.44 & 7.98 & 63.88 & 75.36 \\
            &                           & full comment         & 71.5026 & 10.57 & 1.87 & 0.1183 & 0.0096 & 0.0973 & 1.39 & 12.93 & 65.48 & 73.72 \\
            \cline{3-13}
            & \multirow{3}{*}{ChatGLM3-6B} 
                & w/o tuning           & 78.3225 & 12.36 & 1.38 & 0.1279 & 0.0064 & 0.0949 & 3.19 & 20.78 & 63.21 & 84.23 \\
            &                           & one random comment   & 66.1434 & 14.36 & 2.61 & 0.1403 & 0.0127 & 0.1016 & 1.69 & 18.12 & 68.45 & 85.85 \\
            &                           & full comment         & 66.4285 & 14.29 & 2.62 & 0.1396 & 0.0124 & 0.1031 & 1.08 & 14.75 & 69.36 & 85.82 \\
        \midrule

        \multirow{9}{*}{\makecell[l]{职场体验讨论小组 \\ (WEDG)}} 
            & \multirow{3}{*}{LLaMA3.1-8B} 
                & w/o tuning           & 105.6002 & 14.17 & 2.07 & 0.1205 & 0.0069 & 0.0949 & 1.77 & 17.91 & 64.47 & 86.11 \\
            &                           & one random comment   & 41.6220 & 9.85 & 3.36 & 0.1236 & 0.0152 & 0.1128 & 2.97 & 26.09 & 66.67 & 87.49 \\
            &                           & full comment         & 39.7904 & 15.49 & 3.07 & 0.1439 & 0.0120 & 0.1121 & 1.81 & 18.59 & 70.67 & 87.16 \\
            \cline{3-13}
            & \multirow{3}{*}{LLaMA2-7B} 
                & w/o tuning           & 58.0711 & 10.06 & 1.15 & 0.1106 & 0.0063 & 0.0920 & 2.39 & 14.95 & 59.87 & 76.46 \\
            &                           & one random comment   & 46.1291 & 10.31 & 1.91 & 0.1150 & 0.0109 & 0.0931 & 2.23 & 17.78 & 65.82 & 80.27 \\
            &                           & full comment         & 47.4841 & 10.75 & 2.07 & 0.1115 & 0.0106 & 0.0903 & 2.02 & 15.41 & 66.10 & 75.08 \\
            \cline{3-13}
            & \multirow{3}{*}{ChatGLM3-6B} 
                & w/o tuning           & 81.8357 & 12.11 & 1.61 & 0.1155 & 0.0066 & 0.0935 & 2.08 & 16.43 & 60.51 & 84.49 \\
            &                           & one random comment   & 53.8756 & 10.08 & 2.63 & 0.1193 & 0.0130 & 0.1029 & 2.60 & 21.94 & 67.28 & 85.97 \\
            &                           & full comment         & 50.6372 & 13.12 & 2.57 & 0.1277 & 0.0113 & 0.1012 & 1.92 & 17.00 & 66.49 & 85.83 \\
        \bottomrule
    \end{tabular}%
    }
    \caption{Experiment Results by Dataset, Model, and Setting}
    \label{tab:results}
\end{table}

%% file: tables/human_eva.tex
\begin{table}[htb]\small\centering
\begin{tabular}{lcccc}
\hline
\textbf{Group Name}     & \textbf{Empathy} & \textbf{Relevance} & \textbf{Fluency} & \textbf{Overall} \\
\hline
\textbf{\underline{职场吐槽大会(WRC)}} &  &  &  & \\
{\small\textbf{LLaMA2}} & 1.94 & 2.01 & 1.86 & 1.89\\
{\small\textbf{ChatGLM3}} & 2.36 & 2.60 & 2.86 & 2.57 \\
{\small\textbf{LLaMA3.1}} & 2.36 & 2.94 & 3.01 & 2.80\\
\hline
\textbf{\underline{人生问题研究社(LPRS)}}  &  &  &  & \\
{\small\textbf{LLaMA2}}& 1.95 & 1.97 & 1.81 & 1.75 \\
{\small\textbf{ChatGLM3}} & 2.70 & 2.98 & 2.88 & 2.83 \\
{\small\textbf{LLaMA3.1}} & 2.86 & 3.36 & 3.68 & 3.23 \\
\hline
\end{tabular}
\vspace{1em}
\caption{Human evaluation results of three open-source LLMs by two annotators on two discussion groups.}
\label{tab:humam_eva}
\end{table}

%% file: tables/case.tex
\begin{table}[htbp]
    \centering
    \begin{subtable}{\textwidth}\small\centering
        \begin{tabular}{@{} l l l @{}}
        \hline
        \textbf{Source} & \textbf{Setting} & \textbf{Content} \\
        \hline
        \textbf{Post} & & \begin{tabular}[c]{@{}l@{}} Colleague gatekeeping travel expenses. \\ Finance lady made me fetch pointless docs. \\Three days later, zero reimbursement given!!\\ I'm an efficiency freak; this drives me nuts.\end{tabular}\\
        \hline
        \multirow{2}{*}{ChatGLM} & \textit{w/one rand cmnt} & \begin{tabular}[c]{@{}l@{}} Been there, done that. Absolutely infuriating. \end{tabular} \\[3pt]
         & \textit{w/full cmnts} & \begin{tabular}[c]{@{}l@{}}Been there. My boss made me go get a signature,\\then told me to forward the files to her,\\who then told me to forward them to her boss.\end{tabular} \\ \noalign{\medskip}
         
        \multirow{2}{*}{LLaMA2} & \textit{w/one rand cmnt} & \begin{tabular}[c]{@{}l@{}} Don't be mad, just get the documents all done.\end{tabular} \\[3pt]
         & \textit{w/full cmnts} & \begin{tabular}[c]{@{}l@{}}Is she trying to give you a hard time again?\end{tabular} \\ \noalign{\medskip}
         
        \multirow{2}{*}{LLaMA3.1} & \textit{w/one rand cmnt} & \begin{tabular}[c]{@{}l@{}}Don't get mad; it's her problem, not yours.\end{tabular} \\[3pt]
         & \textit{w/full cmnts} & \begin{tabular}[c]{@{}l@{}}Don't get mad. Finance people have jobs to do,\\work has to be done, signatures have to be collected.\\No need to engage; just focus on getting your work done.\end{tabular} \\
        \hline 
        Real Life & & \begin{tabular}[c]{@{}l@{}}Just stick to protocol; finance gets in the way a lot.\\Ask if others get it paid with their salary or separately.\end{tabular} \\
        \hline
        \end{tabular}
        \caption{Case study of example 1.}
        \label{tab:case_study:subtable1}
    \end{subtable}

    \vspace{1.5em}

    \begin{subtable}{\textwidth}\small\centering
        \begin{tabular}{@{} l l l @{}}
        \hline
        \textbf{Source} & \textbf{Setting} & \textbf{Content} \\
        \hline
        \textbf{Post} & & \begin{tabular}[c]{@{}l@{}}Had a massive reading appetite last year and read tons.\\This year I'm in a total slump—what do I do?\\Just can't get through a single book right now.\end{tabular}\\
        \hline
        \multirow{2}{*}{ChatGLM} & \textit{w/one rand cmnt} & \begin{tabular}[c]{@{}l@{}}Just ignore it. If you can't read, don't read;\\and if you don't read, don't...\end{tabular} \\[3pt]
         & \textit{w/full cmnts} & \begin{tabular}[c]{@{}l@{}}If your desire to read is real, don't overthink\\it. There are only so many books; read one a day,\\and you'll finish them all in a year.\end{tabular} \\ \noalign{\medskip}
         
        \multirow{2}{*}{LLaMA2} & \textit{w/one rand cmnt} & \begin{tabular}[c]{@{}l@{}}This year just can't read anymore bump one read\\book bump two books\end{tabular} \\[3pt]
         & \textit{w/full cmnts} & \begin{tabular}[c]{@{}l@{}}If you can't read, just space out and ignore it.\end{tabular} \\ \noalign{\medskip}
         
        \multirow{2}{*}{LLaMA3.1} & \textit{w/one rand cmnt} & \begin{tabular}[c]{@{}l@{}}Try picking up some lighter, fun books;\\maybe checking out sci-fi novels is worth a shot.\end{tabular} \\[3pt]
         & \textit{w/full cmnts} & \begin{tabular}[c]{@{}l@{}}If you can't read, don't force it. Find something else to do?\end{tabular} \\
        \hline 
        Real Life & & \begin{tabular}[c]{@{}l@{}}Read when the mood strikes, or switch hobbies.\\Picking up entertaining books helps—even reading\\manga works fine.\end{tabular} \\
        \hline
        \end{tabular}
        \caption{Case study of example 2.}
        \label{tab:case_study:subtable2}
    \end{subtable}

    \caption{Case study of two examples from ``Workplace Roast Conference'' and  ``Life Problem Research Society'' with generated comments from ChatGLM, LLaMA2, and LLaMA3.1.}
    \label{tab:case_study_main}
\end{table}

%% file: chapter/conclusion_future_work.tex
\section{Conclusion and Future Work}

\subsection{Conclusion}

In this paper we introduce the first study of empathetic comment
generation on social media. We begin by constructing a large‑scale
dataset drawn from five datasets, comprising more than
$140{,}000$ posts and approximately $850{,}000$ empathetic comments.
Extensive experiments are then conducted with several open‑source
large language models. Automatic metrics show that fine‑tuned LLMs
achieve only moderate performance, while human evaluation confirms
that producing genuinely human‑like empathetic comments remains a
pronounced challenge. This finding directly reflects the authentic,
causal, and intricately complex character of our dataset. Further
diagnostic analyses uncover the specific limitations of current LLMs
and, in turn, delineate concrete directions for advancing
empathetic generation capabilities.  

\subsection{Future Work}
Our experiments show that different fine-tuned LLMs only achieve moderate performance in our dataset. Further analyses demonstrate that these LLMs cannot understand the underlying emotions and capture the complicated patterns to respond like humans. Therefore, one future direction is to develop a more sophisticated mechanism or algorithm for LLMs to understand implicit human emotions better and generate human-like empathetic comments. Although several previous works~\cite{lee-etal-2022-gpt,sharma-etal-2020-computational} have exploited the automatic empathy evaluation, their proposed automatic evaluation models are all trained on the English language and the formal one-on-one conversations, which are unsuitable for our dataset. Therefore, another future task is to train a suitable Chinese-based social media evaluation model for automatic empathy evaluation.
